\documentclass[10pt,cameraready]{ieeeconf}
\ifdefined\pdftrailerid\pdftrailerid{}\fi
\title{Retention Over Correction? Auditing Round-Trip Filtering in Small-Budget GUI Grounding}
\renewcommand{\ttdefault}{cmtt}
\addauthor{Rongzheng Liu}{1}
\addauthor{Weidong Yang}{corr}
\addaffiliation{1}{}{Fudan University\quad}
\addemail{1}{rzliu26@m.fudan.edu.cn}
\addaffiliation{corr}{*}{Corresponding author.}
\usepackage{booktabs}
\AtBeginDocument{\hypersetup{pdfauthor={Rongzheng Liu, Weidong Yang},pdfcreator={}}}
\begin{document}
\bstctlcite{IEEEcontrol}
\maketitle
\begin{abstract}
Round-trip filtering screens generated GUI grounding requests by keeping only descriptions a teacher can localize on the screenshot. Aggregate accuracy alone hides whether filtering repairs missed clicks or preserves existing hits. We evaluate it on Qwen3.5-4B with fixed annotated targets, matched control composition, and a fixed R0 teacher over three rounds (S1). Neither seed met the primary criterion for an accuracy gain on both ScreenSpot-Pro and UI-Vision. In a secondary UI-Vision analysis (seed B, $1\times$), filtering retained 68 more hits but fixed 51 fewer errors; correction estimates were negative in all four seed-and-rate pairs (smallest-loss interval spans zero). Against the original A100-trained low-rate Direct model, all four filtered checkpoints led on Pro and trailed on UI-Vision. Evaluating these filters requires separating retention from correction and comparing with lower-rate unfiltered training.
\end{abstract}

\section{Introduction}
GUI grounding maps a request to a location on a screenshot. In high-resolution professional software, the target often sits among nearly identical toolbar icons~\cite{li2025screenspotpro}, so an update can teach a model to distinguish left from right alignment while shifting a previously correct click onto a neighbor. Aggregate accuracy hides that trade-off and reports only the net change.

\begin{figure*}[!t]
\centering
\includegraphics[width=\textwidth]{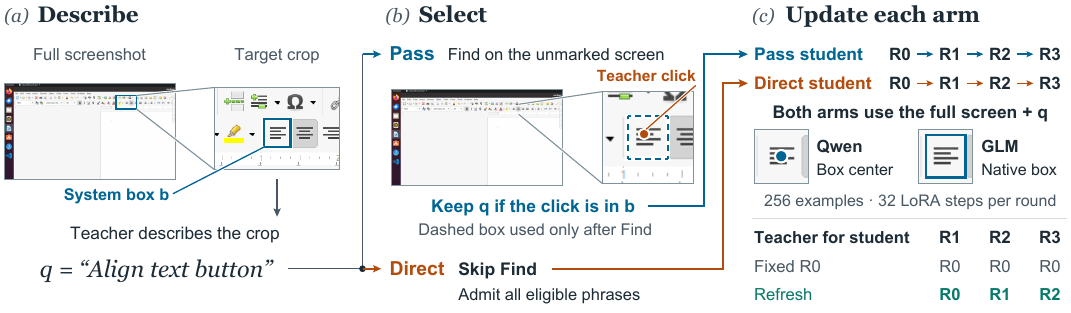}
\caption{Training loop. Pass checks the teacher's click against the dashed box only after Find, which Direct skips. We train the two students separately on annotated targets (Qwen box centers, GLM native boxes). Each teacher stays at R0 or follows its own student (Refresh).}
\label{fig:protocol}
\end{figure*}

We generate requests for accessibility-labelled targets lacking human instructions~\cite{wu2025osatlas}. A teacher describes a cropped control and then attempts to localize it on the full screenshot from that phrase. We call keeping successful round trips \emph{Pass} and admitting eligible descriptions regardless of localization \emph{Direct} (Fig.~\ref{fig:protocol}). Both train on the annotated target. Pass filters ambiguous phrasing, yet can also discard controls hard for the teacher to locate.

An accuracy gain alone does not measure the value of that check. On ScreenSpot-Pro, Pass finished 74 hits ahead of Direct in two Qwen3.5-4B comparisons: on the original sets, 31 came from additional corrections of the initial model (R0), whereas in one matched run (seed B, $1\times$) Pass held the same 74-hit lead with no difference in corrections.

To test whether Pass improves accuracy jointly on Pro and UI-Vision~\cite{nayak2025uivision} after three rounds, we match both sets, compare two learning rates, and average paired differences per seed. Neither seed met this criterion. Checking individual clicks and smaller steps shows why: on UI-Vision, matched Pass fixed fewer misses across both seeds and rates, and on GLM even the best third-round update fell below R0. Table~\ref{tab:list} lists eight checks from these runs. The supplement recomputes Tables~\ref{tab:q}--\ref{tab:glm} and Fig.~\ref{fig:glm} from item outcomes.

\section{Related Work}
\textbf{Grounding and verification.}
Round-trip checks build on the link between generating and comprehending referring expressions~\cite{mao2016unambiguous}. BiGrounder conditions a semantic reward on successful localization~\cite{bigrounder2026}, and CycleGRPO scores reconstruction overlap~\cite{cyclegrpo2026}; we adapt the BiGrounder gate to offline admission with a single greedy attempt. Related GUI methods select examples with mixed outcomes (GUI-Shift~\cite{guishift2026}), rely on external verification (ViGPO~\cite{vigpo2026}), check consistency across views (VISTA~\cite{vista2027}), or reward label-free agreement among locally re-examined clicks (GSVPO~\cite{gsvpo2026}). Verifiers can favor plausible mistakes~\cite{confwrong2026}. To separate admission from target construction, both arms train on annotated targets while Find controls admission only. WinDOM saw a flatter filtered trajectory while replacing box centers with teacher distributions~\cite{windom2026}; we hold the annotated target fixed per backbone.

\textbf{Teacher updates.}
In verified self-training~\cite{singh2024restem}, replacing the teacher with its student~\cite{xie2020noisystudent} couples data generation to earlier updates~\cite{minrsi2026}. Refreshing a privileged teacher helped mathematical reasoning~\cite{yin2026rsiopd}, and teacher timing affects on-policy distillation~\cite{teachermove2027}. GUI training loops rely on on-policy self-distillation (GUI-SD~\cite{guisd2026}), alternating generator and verifier updates (Double-Helix~\cite{doublehelix2026}), or iterative task generation and reward learning (UI-Genie~\cite{uigenie2025}). Instead, we compare two offline admission rules using fresh screenshots each round under a teacher either fixed at R0 or refreshed from the previous student.

\textbf{Changes on individual items.}
Positive-congruent training tracks lost hits~\cite{yan2021pct}, predictive churn counts disagreements~\cite{bahri2021churn}, and RAGFlip separates retention from repair~\cite{ragflip2026}. Under abstention, similar accuracy can mask a trade-off between the two~\cite{zhang2026abstention}, and tuning standard fine-tuning for both retention and gain can narrow its gap to methods built to curb forgetting~\cite{joshi2026tune}. Here we examine whether tuned Direct can fix as many misses as Pass while retaining at least as many hits. Whereas continual GUI learning varies domains~\cite{continualgui2026} and Failure Migration tracks agent retries~\cite{failuremig2027}, we pair outcomes on the same request and screenshot across training arms and rounds.

\begin{table}[!t]
\caption{Coverage and admission. Yield is R1 Find hits per attempt or available small controls per quota for stopped runs.}
\label{tab:scope}
\centering\footnotesize
\setlength{\tabcolsep}{7pt}
\renewcommand{\arraystretch}{.95}
\begin{tabular*}{\linewidth}{@{\extracolsep{\fill}}lrrrr@{}}
\toprule
& \multicolumn{3}{c}{R0 Acc.\ (\%)} & \\
\cmidrule(lr){2-4}
Backbone & Pro & UI & v2 & Yield\\
\midrule
Qwen3.5-4B~\cite{qwen35_2026} & 41.37 & 43.62 & 91.43 & 464/1956\\
\multicolumn{5}{@{}l}{\hspace{.7em}\scriptsize Hybrid attention. Up to 16 points with R0. Two matched seeds and rates.}\\
\multicolumn{5}{@{}l}{\hspace{.7em}\scriptsize Fixed S1 to R3, fixed $P$ also on S2. Refresh S1--S3.}\\
\addlinespace[2.5pt]
Qwen3-VL-4B~\cite{qwen3vl2025} & 44.40 & 35.72 & 93.00 & 585/2000\\
\multicolumn{5}{@{}l}{\hspace{.7em}\scriptsize Dense. Refresh S1--S2, $P,D$ through R3. Retention led on Pro.}\\
\addlinespace[2.5pt]
GLM-4.6V-Flash~\cite{glm46} & 30.04 & 21.50 & 89.54 & 431/1999\\
\multicolumn{5}{@{}l}{\hspace{.7em}\scriptsize 9B. Fixed S1, all arms below R0 at R3. 1,942 valid returns.}\\
\addlinespace[2.5pt]
Fara-1.5-4B~\cite{fara15_2026} & 35.10 & 54.23 & 90.41 & 223/230\\
\multicolumn{5}{@{}l}{\hspace{.7em}\scriptsize GUI-adapted Qwen3.5. Completed R1, stopped at R2 selection.}\\
\addlinespace[2.5pt]
Qwen2.5-VL-3B$^{\ast}$~\cite{qwen25} & 0.70 & 0.85 & 7.15 & 5/230\\
\multicolumn{5}{@{}l}{\hspace{.7em}\scriptsize $^{\ast}$Fixed 0--1,000 normalized grid in place of native pixel coordinates.}\\
\addlinespace[2.5pt]
Gemma-4-E4B$^{\ddagger}$~\cite{gemma4} & 2 & 12 & 65 & 225/230\\
\multicolumn{5}{@{}l}{\hspace{.7em}\scriptsize $^{\ddagger}$Stratified gates of 100 items each. Projected yield below quota.}\\
\bottomrule
\end{tabular*}
\end{table}

\section{Diagnostic Protocol}\label{sec:protocol}
\subsection{What enters a round}

Each round starts with 2,000 accessibility boxes on 300 OS-Atlas Linux screenshots. We partition the pool three ways (S1--S3); images can recur across partitions but never across rounds within a partition, and test items are fixed. With a fixed teacher, R0 describes each crop (\emph{Describe}). Pass also asks R0 to locate the control from that phrase (\emph{Find}). Under Refresh, each arm's previous student teaches the next round.

Describe sees the target crop and, where space permits, a padded crop, and is asked for a short English noun phrase giving appearance and function. For Qwen we keep single lines of 3--18 words up to 140 characters and reject coordinate or screen-position shortcuts. Find sees the unmarked image $I$ and phrase $q$. Given the hidden box $b$ and teacher click $f(I,q)$, the admission indicators for eligible phrases are
\begin{equation}
 A_P=\mathbf{1}\{f(I,q)\in b\},\qquad A_D=1.
\label{eq:gate}
\end{equation}
An invalid click fails Pass ($P$) but is irrelevant to Direct ($D$). We sort by a hash of seed and item ID, cap each normalized phrase at two examples and select 230 small controls and 26 text targets. Both arms use the annotation as supervision even if the teacher clicked elsewhere.

\begin{table*}[!t]
\caption{Qwen3.5-4B at R3, evaluated on RTX 3090. Bold gaps have paired 95\% cluster intervals excluding zero (percentage points, pp). Rows a--e use fixed R0 on S1. Rows b--c average matched Pass minus matched Direct equally over $1\times$ and $0.3\times$ per seed. Row f averages three Refresh partitions.}
\label{tab:q}
\centering\footnotesize\thinmuskip=1mu
\setlength{\tabcolsep}{1pt}
\renewcommand{\arraystretch}{1.04}
\begin{tabular*}{\linewidth}{@{\extracolsep{\fill}}lcccccc@{}}
\toprule
&\multicolumn{3}{c}{ScreenSpot-Pro (26 applications)} &\multicolumn{3}{c}{UI-Vision (83 platforms)}\\
\cmidrule(lr){2-4}\cmidrule(lr){5-7}
Comparison & $\Delta$Acc & $\Delta$Ret & $\Delta$Cor & $\Delta$Acc & $\Delta$Ret & $\Delta$Cor\\
\midrule
(a) Original $P-D$ & {\boldmath$+4.68$} & {\boldmath$+6.57$} & {\boldmath$+3.34$} & $+1.52$ & {\boldmath$+5.43$} & $-1.50$ \\
 & $[+2.88,+6.52]$ & $[+3.74,+9.62]$ & $[+1.21,+5.44]$ & $[-0.17,+3.20]$ & $[+2.82,+7.90]$ & $[-3.54,+0.60]$ \\
\midrule
(b) Matched A & $+0.51$ & {\boldmath$+2.14$} & $-0.65$ & {\boldmath$-1.98$} & $+0.97$ & {\boldmath$-4.25$} \\
 & $[-0.65,+1.70]$ & $[+0.88,+3.48]$ & $[-2.26,+1.00]$ & $[-3.12,-0.87]$ & $[-0.65,+2.59]$ & $[-5.91,-2.72]$ \\
(c) Matched B & {\boldmath$+3.07$} & {\boldmath$+7.19$} & $+0.16$ & $+0.56$ & {\boldmath$+5.37$} & {\boldmath$-3.15$} \\
 & $[+1.82,+4.35]$ & $[+4.85,+10.12]$ & $[-1.31,+1.52]$ & $[-0.49,+1.65]$ & $[+3.77,+6.99]$ & $[-4.52,-1.79]$ \\
\midrule
(d) $D_{0.3}^{\dagger}-D$ & {\boldmath$+2.72$} & {\boldmath$+7.19$} & $-0.43$ & {\boldmath$+3.39$} & {\boldmath$+8.54$} & $-0.60$ \\
 & $[+0.81,+4.66]$ & $[+4.94,+9.83]$ & $[-2.77,+1.85]$ & $[+2.02,+4.84]$ & $[+6.46,+10.72]$ & $[-2.45,+1.32]$ \\
(e) $P-D_{0.3}^{\dagger}$ & {\boldmath$+1.96$} & $-0.61$ & {\boldmath$+3.78$} & {\boldmath$-1.86$} & {\boldmath$-3.10$} & $-0.90$ \\
 & $[+0.65,+3.34]$ & $[-2.80,+1.35]$ & $[+2.16,+5.56]$ & $[-3.37,-0.37]$ & $[-5.32,-0.98]$ & $[-2.87,+1.02]$ \\
\midrule
(f) Refresh $P-D$ & {\boldmath$+3.46$} & {\boldmath$+5.71$} & {\boldmath$+1.87$} & $-0.08$ & {\boldmath$+2.63$} & {\boldmath$-2.17$} \\
 & $[+2.29,+4.56]$ & $[+3.62,+7.94]$ & $[+0.38,+3.23]$ & $[-0.98,+0.84]$ & $[+0.95,+4.31]$ & $[-3.60,-0.85]$ \\
\bottomrule
\end{tabular*}
\par\smallskip\raggedright\footnotesize
Unsubscripted $P,D$ use $1\times$. Rows a, d and e use unmatched sets. $^{\dagger}D_{0.3}$ trained on A100~40~GB. Matched arms share 120--129/256 rows each round, including 26 identical text anchors alongside 230 controls. R3 standardized length differences for controls were $-0.17$ for characters and $-0.18$ for words. Intervals condition on trained checkpoints and exclude training variation.
\end{table*}

During training, the student receives the full screenshot and generated request without the target crop. Qwen predicts the box midpoint on a 0--1,000 integer grid with loss restricted to response tokens, while GLM predicts native box corners. A hit occurs when the predicted center or valid point falls inside the original box (including its boundaries), and invalid outputs count as misses. Both models decode greedily, using up to 384 image tokens for Qwen and 512 for GLM during Find and training. Each round continues rank-16 LoRA (scale 32) on language attention projections, restarting AdamW with cosine decay over 32 updates of eight examples from a reference rate of $10^{-4}$.

For Qwen, we encode the target as a JSON point, rounding normalized coordinates to the nearest integer with ties to even. At evaluation we allow 48 generated tokens and require one unambiguous pair in range, which we map back to the original image dimensions and clip to the pixel range. For GLM we decode the native location markers and accept an integer box or point.

\subsection{Paired outcomes and uncertainty}
Of $N$ items, let $H$ be R0 hits and $M=N-H$ its misses. Retention (Ret) is the fraction of hits still correct, correction (Cor) the fraction of misses now correct. With a common baseline, the accuracy gap between two arms decomposes as
\begin{equation}
 \Delta\mathrm{Acc}=\frac{H}{N}\Delta\mathrm{Ret}+\frac{M}{N}\Delta\mathrm{Cor}.
 \label{eq:parts}
\end{equation}
Let $h=H/N$ and $m=M/N$. For Qwen3.5 on UI-Vision ($H=773$, $M=999$), matched seed A retained 7.5 more hits but corrected 42.5 fewer misses. The accuracy gap was \mbox{$(7.5-42.5)/1772\times100=-1.98$ pp} (Table~\ref{tab:q}b).

Before bootstrapping, we average paired items across rates or partitions so that a win at one rate and a tie at the other contributes half a hit, and repeated requests across Refresh partitions are not double-counted. Sorting by item ID and numbering clusters by first appearance, we resample whole clusters with replacement 10,000 times (PCG64 seed 20261211), reusing draws across arms and recomputing both denominators at each draw. Reported 95\% intervals are the 2.5th and 97.5th percentiles and reflect evaluation sampling conditional on the checkpoints, excluding training variability.

\subsection{Four controls}
Composition matching rebuilds both arms from strata that both can draw from. Each stratum fixes source, type, resolution, accessibility role, a bin for the short side relative to the square root of image area, and whether aspect ratio exceeds 1.5. For example, if only three examples pass in a cell of ten, each arm draws at most three. Direct may draw passing examples too. We cap the count at the smaller pool size, fill toward the original Direct allocation and redistribute the shortfall over strata with spare capacity. Within each cell, Direct ignores Find status and both arms share the same text anchors. Two training seeds vary the order and training randomness on identical selected rows. We compare matched arms at each rate and give both rates equal weight in each item gap.

The learning-rate control lowers Direct to $0.3\times$ or $0.1\times$. The duration control compares rankings at R1 and R3; the matching and GLM runs train through R2 without scoring it. The benchmark control evaluates the same checkpoints on UI-Vision as well as Pro.

For matched Qwen3.5 runs, the locked primary endpoint is the R3 accuracy gap of matched Pass over matched Direct. It is met if, after averaging rates, both benchmark lower bounds exceed zero and all four rate-by-benchmark estimates are nonnegative. Retention and correction are secondary. Both matched arms train and run on RTX 3090. For a replacement decision, we compare each matched Pass model with the same original low-rate Direct checkpoint ($D_{0.3}$). We require nonnegative accuracy gaps on both tests, with lower bounds above $-1.0$ pp.

\subsection{Benchmarks and hardware}
Table~\ref{tab:scope} separates completed runs from qualification checks. We evaluate 1,581 Pro items, 1,772 UI-Vision Basic requests and, where available, all 1,272 ScreenSpot-v2 items~\cite{screenspotv2} (v2, the complete desktop, mobile and web splits). We cluster by application on Pro, platform on UI-Vision and screenshot on v2 (730 clusters). Prompt development used 20 items each from Pro and v2. We examined UI-Vision results after developing the original pipeline but before designing the matching study, whose analysis rules we locked by SHA-256 before training seed A. We added seed B after seeing A.

The training and evaluation pools had no exact SHA-256 overlap. Five UI-Vision requests had a near match within six perceptual hash bits. Removing them left the matched accuracy conclusions unchanged (A $-1.98$ $[-3.12,-0.86]$, B $+0.59$ $[-0.48,+1.68]$ pp).

Changing the Qwen3.5 R0 evaluation from RTX 3090 to A100 flipped 51 Pro, 41 UI-Vision and five v2 hit labels. UI-Vision thus has 999 R0 misses on RTX 3090 (Table~\ref{tab:q}) and 990 on A100. We use each reference's own misses in Sec.~\ref{sec:rate}.

\section{Results}
\subsection{Unmatched training sets}
At $1\times$ on Qwen3.5, Pass scored 719 Pro hits at R3 against 645 for Direct and 654 at R0. The $+4.68$ pp lead narrowed to $+1.52$ pp on UI-Vision, where the correction estimate changed sign and the accuracy interval included zero (Table~\ref{tab:q}a).

Because rows a--e use a fixed R0 teacher, comparing rows f and a changes both the teacher schedule and the partitions. On S1--S2, where both schedules ran, Refresh Pass minus fixed-R0 Pass was $-0.28$ pp $[-1.42,+0.90]$ in Pro accuracy.

\subsection{Sources of the 74-hit lead}\label{sec:clicks}
On Qwen3.5, Pass retained 589 of the 654 Pro hits at R0 and Direct 546, while the two arms corrected 130 and 99 of the 927 misses. Of the 74-hit lead, retention thus supplied 43 hits and correction 31. Their weighted contributions differed by $+0.76$ pp $[-0.96,+2.24]$ (retention minus correction), so the ordering is descriptive.

Averaged over S1--S3, Refresh Pass also led on Pro. On UI-Vision, its retention gain and correction loss nearly canceled, leaving an accuracy gap of $-0.08$ pp (Table~\ref{tab:q}f).

For Qwen3-VL-4B on Pro, weighted retention $h\Delta\mathrm{Ret}$ contributed $+1.49$ pp $[+0.89,+2.11]$ and $m\Delta\mathrm{Cor}$ $-0.06$ $[-0.95,+0.91]$ to a total Refresh gap of $+1.42$ $[+0.23,+2.65]$ over S1--S2.

After the main analysis we tested these same unmatched Refresh checkpoints on UI-Vision. This exploratory analysis gave contributions of $+1.35$ $[+0.51,+2.20]$ and $-1.95$ $[-2.78,-1.11]$ and a gap of $-0.59$ $[-1.87,+0.66]$ (S1 $-2.03$, S2 $+0.85$); removing the five near matches changed neither signs nor which intervals spanned zero.

For GLM, retention also accounted for most of the R3 same-rate lead, and the Pro and UI-Vision correction intervals span zero (Table~\ref{tab:glm}).

\subsection{Matched Qwen3.5 study}\label{sec:composition}
Neither matched seed met the primary accuracy criterion. Only seed B had a positive lower bound on Pro, and neither did on UI-Vision. Matched Pass retained more Pro hits in both seeds, but both Pro correction intervals spanned zero (Table~\ref{tab:q}b--c).

On identical $1\times$ training rows, matched Direct scored 704 Pro hits in seed A and 635 in seed B, a 69-hit seed gap that approaches the original 74-hit gap between arms but cannot serve as its standard error. Because rows a and d--f and Table~\ref{tab:glm} each rely on a single seed, they carry no direct measure of training spread; at R3, same-rate Pro $\Delta$Ret was positive in both the partition averages and the two matched S1 seeds.

Lowering the rate shifted the matched Pro accuracy gap by \mbox{$+1.01$ pp $[-0.70,+2.67]$} in A and $-3.23$ $[-4.94,-1.49]$ in B. At $1\times$, the matched Pro correction differences were $-0.86$ pp $[-3.00,+1.39]$ in A and $0.00$ $[-2.30,+2.04]$ in B. In B at $1\times$, each arm corrected 108 misses, so the 74-hit lead of matched Pass ($+4.68$ pp $[+2.76,+6.59]$) came from retained hits alone.

On UI-Vision, Pass corrected 38 and 47 fewer of the 999 misses in A and 51 and 12 fewer in B ($1\times$, $0.3\times$, respectively). The four comparisons reuse the same requests. The interval for the smallest loss spans zero (supplement, \textsf{by\_seed.csv}). The rate averages were $-4.25$ and $-3.15$ pp (Table~\ref{tab:q}b--c). Both seeds showed losses on icons (898 misses) and text (101) despite shared text anchors (Appendix Table~A3).

\suppressfloats[t]
\begin{figure}[t]
\centering
\includegraphics[width=\columnwidth]{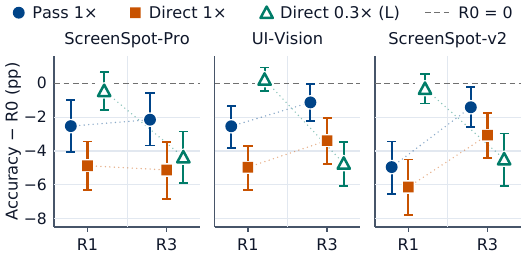}
\caption{GLM-4.6V-Flash accuracy relative to R0 with paired 95\% cluster intervals. All arms trained and ran on A100~40~GB. Dotted guides link the two evaluated rounds; R2 received training only.}
\label{fig:glm}
\end{figure}

Rows b--c rebuild both sets and average two rates, so subtracting row a cannot measure the effect of matching alone. After deduplication, Pass had 29, 49 and 31 eligible 1440p controls across rounds, whereas original Direct used 116, 116 and 88. Among the 230 matched controls per arm at R1, Pass and Direct covered 130 and 126 images, with effective counts of 75.36 and 57.25 from the reciprocal of the sum of squared image shares.

\subsection{Learning-rate and duration controls}\label{sec:rate}
On the original Qwen3.5 sets, lowering Direct from $1\times$ to $0.3\times$ improved retention by $+7.19$ pp on Pro and $+8.54$ pp on UI-Vision. Both correction intervals included zero (Table~\ref{tab:q}d).

Against $D_{0.3}$, Pass led on Pro but trailed on UI-Vision (Table~\ref{tab:q}e). On Pro the same Pass checkpoint retained four fewer hits but corrected 35 more misses (31 net hits). The retention interval spanned zero. The $+3.78$ pp correction gain compares unmatched sets, with Pass trained on RTX 3090 and low-rate Direct on A100.

\textbf{GLM over time.}
Low-rate Direct led Pass after one round and trailed it after three on every GLM benchmark (Fig.~\ref{fig:glm}), with all six paired intervals excluding zero (Table~\ref{tab:glm}). It began close to R0 but declined on all three tests.

Pass was the strongest GLM update after three rounds. It still trailed R0, with gaps of $-2.15$ pp $[-3.67,-0.60]$ on Pro, $-1.13$ $[-2.24,-0.06]$ on UI-Vision and $-1.42$ $[-2.57,-0.24]$ on v2. On UI-Vision, GLM Pass led low-rate Direct whereas Qwen3.5 Pass trailed it (Tables~\ref{tab:q}e and~\ref{tab:glm}), though target formats and training regimes also differ.

\suppressfloats[t]
\begin{table}[t]
\caption{GLM-4.6V-Flash on A100~40~GB. Paired gaps in pp [95\% intervals] measure accuracy except for R3 retention and correction ($P3-D3$). $L$ is Direct at $0.3\times$.}
\label{tab:glm}
\centering\footnotesize\thinmuskip=1mu
\setlength{\tabcolsep}{.6pt}
\renewcommand{\arraystretch}{1.04}
\begin{tabular*}{\linewidth}{@{\extracolsep{\fill}}lccc@{}}
\toprule
Pair & Pro & UI-Vision & v2\\
\midrule
$P1-D1$ & $+2.34$ & $+2.43$ & $+1.18$ \\
 & $[+0.99,+3.67]$ & $[+1.24,+3.64]$ & $[-0.32,+2.65]$ \\
$P3-D3$ & $+2.97$ & $+2.26$ & $+1.65$ \\
 & $[+1.29,+4.67]$ & $[+1.01,+3.55]$ & $[+0.24,+3.07]$ \\
$\Delta$Ret & $+12.00$ & $+12.34$ & $+1.76$ \\
 & $[+7.03,+17.77]$ & $[+7.82,+16.88]$ & $[+0.44,+3.12]$ \\
$\Delta$Cor & $-0.90$ & $-0.50$ & $+0.75$ \\
 & $[-2.41,+0.71]$ & $[-1.62,+0.60]$ & $[-6.25,+7.48]$ \\
\midrule
$P1-L1$ & $-2.09$ & $-2.77$ & $-4.64$ \\
 & $[-3.40,-0.86]$ & $[-4.11,-1.62]$ & $[-6.03,-3.29]$ \\
$P3-L3$ & $+2.21$ & $+3.61$ & $+3.07$ \\
 & $[+0.60,+3.89]$ & $[+2.56,+4.74]$ & $[+1.68,+4.45]$ \\
$L3-L1$ & $-3.92$ & $-4.97$ & $-4.17$ \\
 & $[-5.27,-2.70]$ & $[-6.48,-3.57]$ & $[-5.61,-2.78]$ \\
$P3-P1$ & $+0.38$ & $+1.41$ & $+3.54$ \\
 & $[-1.30,+2.14]$ & $[+0.29,+2.58]$ & $[+2.23,+4.91]$ \\
\bottomrule
\end{tabular*}
\par\smallskip\raggedright\footnotesize
We cluster v2 by 730 screenshots. $D$ and $L$ use byte-identical rows. GLM predicts boxes (2,048 evaluation tokens), Qwen centers (1,536). We did not vary the GLM Pass rate or match composition.
\end{table}

\textbf{Correction at a retention floor.}
On the original Qwen3.5 sets, we compute the highest expected correction that Direct can reach while retaining at least as many hits as Pass, using random mixtures of at most two checkpoints (including the zero-update R0), analogous to ROC convex-hull analysis~\cite{provost2001robust}. Because the random choice is independent of the request, both expected rates interpolate linearly; we re-solve within each paired bootstrap draw and subtract the optimum from Pass correction. The grid contains up to 16 points with R0 (16 on Pro and 15 on UI-Vision, omitting only a descriptive half-budget Pass run). At R1 we average two seed-specific margins over separate sets of five and three trained candidates, whereas R3 combines the five R1 and three R3 seed-A Direct checkpoints with R0 (one R1 run used 128 examples and 16 steps).

This frontier uses test outcomes to choose the mixture. It bounds performance within the observed grid and gives no rule for choosing checkpoints on new requests.

A Direct checkpoint dominates Pass if it exceeds Pass on both axes. Even if none does, a mixture can trade surplus retention at one rate for more corrections at another.

\textbf{Sensitivity to the evaluation reference.}
The locked frontier combines earlier RTX 3090 predictions with A100 additions. Re-evaluating all trained checkpoints on A100 while keeping the RTX 3090 R0 reduced the R1 Pro margin from $+3.04$ to $+1.59$ pp. This sensitivity analysis and a second one that also moves R0 to A100 share predictions with the locked comparison (Appendix Fig.~A1).

\textbf{All-A100 sensitivity analysis.} With a common R0 and device type, unmatched Pass corrected more Pro misses than the best feasible mixture at R1 ($+1.72$ pp $[+0.03,+3.50]$) and R3 ($+3.59$ $[+1.89,+5.81]$). Pro informed pipeline development.

For Qwen3.5 on UI-Vision, the all-A100 correction margins had intervals spanning zero at R1 ($-0.30$ pp $[-1.54,+1.16]$) and R3 ($-1.45$ $[-3.34,+0.29]$).

\textbf{A worked comparison.} On UI-Vision at R3 with all-A100 evaluation, $D_{0.3}$ exceeded Pass on both axes (821 vs.\ 795 hits). The 26 extra hits comprised 12 retained and 14 corrected. A Direct mixture with 20\% weight at $1\times$ and 80\% at $0.3\times$ matches the 685 hits Pass retained and corrects an expected 124.4 of 990 misses against 110 for Pass, a Pass margin of $-1.45$ pp.

At R3, lowering Direct to $0.1\times$ raised retention to 91.8\% on Pro and 90.8\% on UI-Vision but reduced correction to 6.8\% and 7.6\%, respectively, both below the $D_{0.3}$--R0 frontier (full grid in the supplement).

\textbf{Joint decision.}
All three references yielded SPLIT, meaning that both Pro lower bounds and both seed-specific Pro R1 estimates were positive while at least one UI-Vision estimate was negative. A wholly negative interval on either benchmark or a dominating Direct checkpoint on Pro would override this result. Both UI-Vision intervals span zero under each reference. The decision does not test whether the margins differ between benchmarks.

\subsection{Teacher yield and participation}
Three backbones fell short of the quota for small controls (Table~\ref{tab:scope}). Qwen3.5-4B completed all rounds, but in R1 its teacher found 350/919 small controls on 720p screens (38.1\%) and only 40/858 on 1440p screens (4.7\%). Fara stopped at R2 selection, whereas Qwen2.5-VL stopped before training with only five eligible small controls under the fixed normalized coordinate interface. For Gemma we projected 225 from eight successes after deduplication among 64 sampled controls. Gemma hit 2/100 Pro items at our single-image budget of 1,120 tokens. On UI-Vision at R0, Fara scored 54.23\% despite 35.10\% on Pro, while Qwen2.5-VL scored 0.85\% with 520 of 1,772 responses invalid. These shortfalls limit participation under our quotas. Missing a quota precludes estimating a filtering effect for that round.

\begin{table}[!t]
\caption{Eight checks for reporting filters (Table~\ref{tab:q}, RTX 3090; Table~\ref{tab:glm}; Appendix Fig.~A1), in pp. Row~1 shows weighted Eq.~\eqref{eq:parts} terms (sum matches before rounding).}
\label{tab:list}
\centering\footnotesize
\setlength{\tabcolsep}{2pt}
\renewcommand{\arraystretch}{1.08}
\begin{tabular*}{\linewidth}{@{\extracolsep{\fill}}lll@{}}
\toprule
Check & Risk & What changed here\\
\midrule
1. Split by R0 & Cancellation & Refresh UI $-0.08$ =\\
 & & $+1.15$ Ret, $-1.22$ Cor\\
\addlinespace[1.5pt]
2. Second test & Tuning bias & Original $+4.68$ Pro,\\
 & & $+1.52$ UI (CI spans 0)\\
\addlinespace[1.5pt]
3. Match both & Sample mix & Pro Cor $1\times$ $+3.34$, matched\\
 & & rate means $-0.65$, $+0.16$\\
\addlinespace[1.5pt]
4. Tune Direct & Step size & $P-D_{0.3}$ UI $-1.86$\\
 & & Frontier SPLIT\\
\addlinespace[1.5pt]
5. Score twice & Early ranking & GLM $L1>P1$, $P3>L3$\\
 & & on all three tests\\
\addlinespace[1.5pt]
6. Keep R0 & Net losses & All GLM arms below R0\\
 & & after three rounds\\
\addlinespace[1.5pt]
7. Count yield & Sparse strata & 1440p Pass 29/49/31\\
 & & Direct 116/116/88 used\\
\addlinespace[1.5pt]
8. Fix device, & Device and & 51 Pro flips at R0,\\
repeat seeds & seed variation & gaps $+0.51$ vs.\ $+3.07$\\
\bottomrule
\end{tabular*}
\end{table}

\section{Discussion: A Reporting Protocol}
One candidate explanation for the UI-Vision trade-off is that the teacher selects familiar controls, which may preserve already correct clicks while offering little help on unfamiliar targets; we did not measure familiarity, and reducing the step size without filtering likewise improved retention on Qwen3.5 (Table~\ref{tab:q}d).

For fixed $\Delta\mathrm{Ret}>0$ and $\Delta\mathrm{Cor}<0$, Eq.~\eqref{eq:parts} implies that the accuracy gap favoring Pass narrows as the baseline hit fraction $h$ drops. Conditional gaps can shift as well: Qwen3.5 achieved similar R0 accuracy on Pro and UI-Vision (Table~\ref{tab:scope}) yet produced original correction estimates of opposite sign (Table~\ref{tab:q}a).

Applying Table~\ref{tab:list} requires retaining records alongside comparisons. Storing item-level R0 outcomes and both denominators under fixed request IDs, device, and image budget enables recomputing Eq.~\eqref{eq:parts}, while stratum-level shortfalls after deduplication show how selection reshaped the pool. Although Direct skips \emph{Find} (in Qwen3.5 R1, 1,956 attempts produced 464 hits before deduplication), we did not measure end-to-end cost. Evaluating both arms relative to R0 over at least two rounds on two benchmarks helps distinguish a lasting gain from an early lead or a smaller decline.

\textbf{Original low-rate comparison.}
In matched seed B ($1\times$, UI-Vision), Pass kept 706/773 hits and fixed 93/999 misses versus 638 and 144 for Direct; trading 51 corrections for 17 hits leaves an interval spanning zero (Appendix Table~A2). That same Pass scored 799 versus 817 for original $D_{0.3}$; across seeds and rates, point estimates favored Pass by 11--21 hits on Pro and original Direct by 18--43 on UI-Vision, so no rate met the practical criterion. Training set, hardware, and admission all differ, testing one replacement rather than a rate search.

\section{Limitations}
\textbf{Support.} Matching covers Qwen3.5-4B on S1 (fixed teacher, two seeds, two tests), giving little evidence on tiny 1440p controls outside common support or v2. Seed B followed seed A; both share the same original comparator rather than repeating those runs.

\textbf{Composition.} Resolution, size, natural pass rate, and anchors covary across designs. Shared rows dilute contrasts, text anchors cannot test text filtering, and screenshot concentration and length remain only partly balanced.

\textbf{Training variation.} Two seeds cannot estimate seed variance, and 26 Pro clusters may under-cover. Secondary intervals lack multiplicity adjustment; intervals spanning zero leave gains and losses plausible.

\textbf{Transfer.} Our exploratory Qwen3-VL results on UI-Vision cover unmatched Refresh arms only.

\textbf{Hardware.} Training Qwen3.5 Pass on RTX 3090 and new Direct runs on A100 confounds the original rate comparisons. Sensitivity analyses reuse predictions rather than replacing the locked result or replicating it independently.

\textbf{GLM.} Fixed-teacher S1 captures a rank reversal in one seed, but without a lower-rate Pass arm or composition matching we cannot estimate the full rate interaction.

\textbf{Scope.} We tested one Linux source and two admission rules at 256 rows and 32 rank-16 LoRA steps per round, which does not support extrapolation to full-parameter or large-scale self-training. Gemma's stratified gates cannot estimate full-test accuracy or performance with tiling.

\section{Conclusion}
On Pro, the same 74-hit lead appeared alongside both a correction gain and a tie. Under these small LoRA budgets, retention contributed more than correction to the estimated equal-rate R3 Pro gap on all three backbones (Refresh uses partition averages); this ordering remains descriptive, as the Qwen3.5 difference interval includes zero and switching to low-rate Direct reverses the estimated retention advantage on the original sets. Neither matched Qwen3.5 seed met the joint accuracy criterion: both yielded fewer UI-Vision corrections, while Pro intervals allowed gains or losses. On GLM, the strongest R3 arm trailed R0. Teams targeting missed clicks should report corrections alongside total hits and compare against R0 and a tuned unfiltered update (Table~\ref{tab:list}).

\providecommand{\BIBdecl}{\raggedright}
\IEEEtriggeratref{2}
\bibliographystyle{IEEEtran}
\bibliography{refs}
\clearpage
\appendix
\enlargethispage{-10\baselineskip}
\setcounter{figure}{0}
\setcounter{table}{0}
\renewcommand{\theHfigure}{Appendix.\arabic{figure}}
\renewcommand{\theHtable}{Appendix.\arabic{table}}
\renewcommand{\thefigure}{A\arabic{figure}}
\renewcommand{\thetable}{A\arabic{table}}
\renewcommand{\ttdefault}{cmtt}
\section{Which reference defines a miss?}
\begin{figure}[!h]
\centering
\includegraphics[width=\columnwidth]{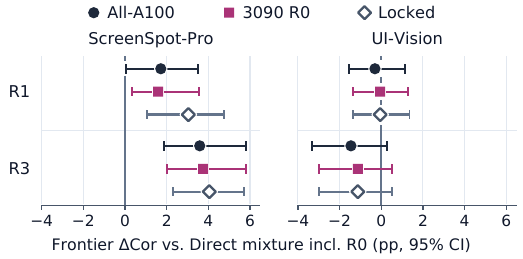}
\caption{Qwen3.5-4B correction margins for unmatched Pass over the best Direct mixture including R0 at the Pass retention floor. Bars show paired 95\% cluster intervals. R1 averages two seeds and R3 uses seed A. Positive margins favor Pass.}
\label{fig:frontier}
\end{figure}

The Qwen3.5-4B comparison asks how many of the initial errors a filtered model (Pass) corrects beyond what an unfiltered model (Direct) can correct while retaining at least as many initial hits. We use the original unmatched sets and the fixed teacher. Figure~\ref{fig:frontier} compares the same checkpoints under three evaluation references.

\textbf{Locked.} The original decision combines historical RTX 3090 predictions, including R0, with A100 predictions for the added Direct runs. In contrast, every evaluation in main Table~2 uses RTX 3090, including the adapter marked with a dagger, trained on A100~40~GB.

\textbf{3090 R0.} The sensitivity analysis labeled \textsf{same\_frozen} in \textsf{probe.csv} retains the RTX 3090 baseline and evaluates all trained checkpoints on A100. On ScreenSpot-Pro, the R1 margin drops from $+3.04$ $[+1.05,+4.74]$ to $+1.59$ $[+0.32,+3.57]$ percentage points (pp) with the same 927 baseline misses.

\textbf{All-A100.} The second sensitivity analysis, \textsf{same\_native}, also evaluates R0 on A100. Changing R0 flips 51 Pro, 41 UI-Vision and five ScreenSpot-v2 labels. The Pro miss count falls to 922. On UI-Vision the two devices give 999 and 990 misses, respectively, because flips in opposite directions partly cancel.

\textbf{Training hardware.} The frontier Pass runs trained on RTX 3090. The added Direct rate runs and the reference-rate repeat D1x trained on A100~40~GB. For other entries an evaluation record alone cannot identify the training device. The A100 evaluations span physical instances.

\section{Reconstructing the frontier}
An entry in \textsf{grid.csv} records retained and corrected counts under the all-A100 reference. Divide each by the corresponding R0 hits and misses. R0 itself retains every hit and corrects no misses. The constraint applies to the number of retained hits, irrespective of which hits survive.

\textbf{Candidate sets.} Use the following labels exactly as listed in the CSV. Include R0 in each set. P1, P1b and P3 are the respective targets. A suffix of \textsf{\_03} or \textsf{\_01} denotes $0.3\times$ or $0.1\times$ the reference rate. D128 uses 128 examples and 16 updates. P128 is descriptive and appears only on Pro.

\noindent R1 A uses D1, D1x, D128, D1\_03 and D1\_01.\\
R1 B uses D1b, D1\_03b and D1\_01b.\\
R3 A adds D3, D3\_03 and D3\_01 to the R1 A set.

\begin{table}[!h]
\caption{Optimal all-A100 mixtures. Weights apply to the left candidate. The other receives the remainder. The last column gives the expected number of corrected misses.}
\label{tab:mix}
\centering\footnotesize
\begin{tabular*}{\linewidth}{@{\extracolsep{\fill}}lllr r@{}}
\toprule
Test & Target & Direct pair & Weight & Corrected\\
\midrule
Pro & P1 & D1x, D1\_03 & $6/17$ & 71.71\\
 & P1b & D1b, R0 & $59/63$ & 79.60\\
 & P3 & D3, D3\_03 & $7/53$ & 89.92\\
UI-Vision & P1 & D1x & $1$ & 88.00\\
 & P1b & D1b & $1$ & 96.00\\
 & P3 & D3, D3\_03 & $1/5$ & 124.40\\
\bottomrule
\end{tabular*}
\end{table}

For every pair with retained counts $r_i<r_P<r_j$, use weight $(r_j-r_P)/(r_j-r_i)$ on $i$. Compare the resulting expected corrections with every feasible single candidate. Subtract the maximum from Pass corrections and divide by R0 misses. Average R1 margins equally after optimizing separately for each seed. Use unrounded values throughout.

For example, the UI-Vision R3 mixture in Table~\ref{tab:mix} retains $0.2(637)+0.8(697)=685$ hits and corrects $0.2(126)+0.8(124)=124.4$ misses. Pass retains 685 hits and corrects 110 misses, giving $100(110-124.4)/990=-1.45$ pp after rounding.

\textbf{Reading the R1 average.} On Pro, P1 corrects 92 misses and P1b corrects 91. Relative to their own optima, the two margins are $+2.20$ and $+1.24$ pp. Their mean is $+1.72$ pp. On UI-Vision, P1 and P1b correct 93 and 85 misses. The margins have opposite signs ($+0.51$ and $-1.11$ pp), so their mean of $-0.30$ pp conceals a change in direction. R3 has no second seed. These R1 averages correspond to C1 in the CSV, and the single R3 margin to C2.

\clearpage
\section{Matched comparisons at R3}
For Qwen3.5-4B, matching rebuilds both training sets from strata shared by the two admission rules. The selected rows stay fixed across training seeds A and B. All results on this page use RTX 3090 evaluation for Qwen3.5 unless otherwise specified. Table~\ref{tab:rate} separates two questions that use different Direct checkpoints.

\begin{table}[!h]
\caption{R3 accuracy gaps in pp with paired 95\% cluster intervals. The upper panel subtracts matched Direct at the same rate from matched Pass. The lower panel subtracts original Direct at $0.3\times$ from matched Pass. Rate refers to Pass.}
\label{tab:rate}
\centering\footnotesize\thinmuskip=1mu
\setlength{\tabcolsep}{1pt}
\renewcommand{\arraystretch}{1.12}
\begin{tabular*}{\linewidth}{@{\extracolsep{\fill}}llcc@{}}
\toprule
Seed & Rate & Pro & UI-Vision\\
\midrule
\multicolumn{4}{l}{Matched Direct at the same rate}\\
A & $1\times$ & $+0.00\;[-1.51,+1.58]$ & $-1.13\;[-2.62,+0.29]$\\
A & $0.3\times$ & $+1.01\;[-0.32,+2.37]$ & $-2.82\;[-4.21,-1.45]$\\
B & $1\times$ & $+4.68\;[+2.76,+6.59]$ & $+0.96\;[-0.72,+2.75]$\\
B & $0.3\times$ & $+1.45\;[+0.45,+2.48]$ & $+0.17\;[-0.99,+1.29]$\\
\midrule
\multicolumn{4}{l}{Original Direct at $0.3\times$}\\
A & $1\times$ & $+1.01\;[-0.40,+2.45]$ & $-2.26\;[-3.68,-0.88]$\\
A & $0.3\times$ & $+1.33\;[+0.07,+2.61]$ & $-2.43\;[-3.83,-1.10]$\\
B & $1\times$ & $+1.33\;[-0.13,+2.68]$ & $-1.02\;[-2.22,+0.17]$\\
B & $0.3\times$ & $+0.70\;[-0.29,+1.64]$ & $-1.86\;[-3.11,-0.71]$\\
\bottomrule
\end{tabular*}
\end{table}

\textbf{Matched Direct.} Main Table~2 averages the two rates within each seed. In A the arms tie on Pro at the reference rate and the UI-Vision estimates favor Direct at both rates. In B both Pro intervals exclude zero, but neither UI-Vision interval does. Neither seed meets the joint primary criterion.

\textbf{Original Direct.} The same low-rate checkpoint serves as the comparator for all four rows in the lower panel. Every UI-Vision estimate is negative, so no row meets the practical criterion even before considering the interval bounds. These comparisons reuse the original run.

\begin{table}[!h]
\caption{Matched Pass minus matched Direct on UI-Vision. Correction gaps in pp average both rates. Parentheses give R0 miss counts. Brackets give paired 95\% intervals.}
\label{tab:type}
\centering\footnotesize\thinmuskip=1mu
\setlength{\tabcolsep}{1pt}
\renewcommand{\arraystretch}{1.12}
\begin{tabular*}{\linewidth}{@{\extracolsep{\fill}}lcc@{}}
\toprule
Seed & Icon (898) & Text (101)\\
\midrule
A & $-3.56\;[-5.28,-1.97]$ & $-10.40\;[-16.83,-4.84]$\\
B & $-2.90\;[-4.40,-1.37]$ & $-5.45\;[-10.40,-1.16]$\\
\bottomrule
\end{tabular*}
\end{table}

\textbf{Item type.} Table~\ref{tab:type} uses each subgroup's own denominator. In A, the average loss of 32 icon corrections and 10.5 text corrections sums to 42.5 fewer corrections overall. In B the corresponding losses are 26 and 5.5. The shared text anchors prevent attributing the text gap to filtering text examples.

\textbf{Sensitivity to near matches.} Excluding the five requests with a near match in the training pool leaves the UI-Vision accuracy gaps at $-1.98$ pp $[-3.12,-0.86]$ for A and $+0.59$ pp $[-0.48,+1.68]$ for B. These estimates average rates as in main Table~2. The training sets stay fixed.

\newpage
\section{What the supplement can reproduce}
Extract the ZIP and run the following command from its root with Python 3.9 or later and NumPy.

\begin{center}
\verb|python3 -B build_v9_numbers.py --verify|
\end{center}

\textbf{Item-level checks.} The two \textsf{Q-} matrices contain ordered pseudonymous item identifiers, cluster indices and binary outcomes for Pro and UI-Vision. The three \textsf{G-} matrices add v2 for GLM. For each matrix, draw clusters with replacement 10,000 times using NumPy PCG64 seed 20261211. Pair arms within each draw and recompute denominators. The 2.5th and 97.5th percentiles describe evaluation uncertainty conditional on the checkpoints.

The checker recovers 36 cells in main Table~2, 24 in main Table~3 and 18 plotted contrasts in main Fig.~2. The frozen JSON key \textsf{F3} indexes that GLM figure. It also checks the difference between weighted contributions and the eight comparisons in the lower panel of Table~\ref{tab:rate}. For the upper panel use \textsf{filter\_1} and \textsf{filter\_03} in \textsf{by\_seed.csv}, restricting to round 3, full mode, all targets and accuracy.

\textbf{Aggregate checks.} The checker uses \textsf{grid.csv} to reconstruct four all-A100 frontier point estimates for Pro and UI-Vision. Each bootstrap draw for Fig.~\ref{fig:frontier} originally required a new optimization on paired items. Aggregate coordinates cannot reproduce these draws. The intervals and the other references in \textsf{probe.csv} are archived, as are the subgroup results in Table~\ref{tab:type}. Select \textsf{filter\_avg} for correction by item type in \textsf{by\_seed.csv}.

\textbf{Decision.} Only Pro and UI-Vision determine the frontier outcome. Under all three references, both Pro lower bounds and both individual R1 Pro margins were positive. At least one UI-Vision estimate was negative. Neither a negative upper bound on either benchmark nor a dominating Pro checkpoint overrode SPLIT. This agreement uses overlapping predictions. It does not measure a difference between benchmarks.

\textbf{Device checks.} The historical identity checks failed. Raw responses agreed on 26 of 50 records and hit labels agreed on 48 of 50. A further check agreed on 28 of 30 decisions. A later continuation matched raw responses and hits on all 908 designated records across two A100 instances. That comparison covers only those records. It does not establish interchangeability with RTX 3090.

\textbf{File guide.} The README lists matching thresholds, checkpoint codes, benchmark version and the scope of the device checks. The file \textsf{admission\_by\_resolution.csv} records Find attempts and hits before deduplication. The complete rate and subgroup summaries, including the five-request exclusion analysis, are in \textsf{by\_seed.csv}. The data files contain no screenshots, model weights or training inputs. Training and the exploratory Qwen3-VL evaluation fall outside the replay.
\end{document}